\documentclass[a4paper, 10pt, conference]{ieeeconf}
\usepackage{FG2027}

\FGfinalcopy 

\IEEEoverridecommandlockouts
\usepackage{amsmath,amssymb}
\usepackage{booktabs}
\usepackage{multirow}
\usepackage{graphicx}
\usepackage{xcolor}
\usepackage{cite}

\def\FGPaperID{288} 

\title{\LARGE \bf
Identity Lives in the Task Outputs: Measuring Re-identification Risk\\
in Multitask Face and Body Embeddings
}

\author{Ricardo Ornelas, Kianna Ng, and Ross Greer\\
\textit{Machine Intelligent, Interaction, and Imagination (Mi$^3$) Laboratory} \\ 
\textit{University of California, Merced}}

\begin{document}

\ifFGfinal
\thispagestyle{empty}
\pagestyle{empty}
\else
\author{Anonymous FG2027 submission\\ Paper ID \FGPaperID \\}
\pagestyle{plain}
\fi
\maketitle

\begin{abstract}
A single embedding that serves many face and body tasks suits settings such
as driver monitoring, where one camera must read emotion, gaze, pose and
action. Such an embedding is also biometric data. We measure how much
identity a multitask face-and-body embedding carries, built on frozen CLIP
and DINOv2 ViT-B backbones, using a learned attacker evaluated on
unseen identities. Our main finding is that identity
is carried by the task outputs themselves. Given only the 154 outputs of
the emotion, age, gaze, pose and action heads, the attacker verifies CelebA
identities with AUC 0.85--0.91, against 0.89--0.94 from the full 1024-D
embedding, and random projections of the embedding to the same width leak
slightly more. This is not specific to our models: the
non-demographic outputs of two public multitask models, FaceXFormer for
faces and Hulk for bodies, verify identities outside their training data
at AUC 0.92. Hard decisions still leak: four class labels alone
give AUC 0.69--0.76, and every hard-decision interface we tested falls
outside our utility tolerance. This persistent leakage is consistent with
what happens when we try to remove identity. Linear subspace removal (including
iterative null-space projection), gradient-reversal
adversaries and two nonlinear erasers either leave identity recoverable
(CelebA AUC at least 0.86 wherever utility is kept) or break a task, and
the nonlinear erasers met our gender and race targets in none of 18 runs.
Cosine-similarity evaluation hides this: after linear identity removal
on DINOv2, cosine AUC falls to 0.53--0.58 while the learned attacker still
reaches 0.74--0.86. Privacy claims for shared human representations should be
tested with learned attackers on disjoint identities.
\end{abstract}

\section{INTRODUCTION}
\label{sec:intro}

A driver-monitoring camera has to answer many questions about one person at
once: where the driver or passenger is looking~\cite{vora2018driver, rangesh2021autonomous}, what their hands
and body are doing~\cite{martin2019driveact,ortega2020dmd}, what state
they are in~\cite{deo2020looking,wang2022survey, greer2023safe}, and auxiliary tasks supporting their safe transit \cite{ahmed2026benchmarking, greer2026looking}. The same holds for
ambient sensing in hospitals and elder care~\cite{haque2020illuminating, wang2025vision}
and for crowd analytics in public spaces~\cite{sindagi2018survey, choi2024evaluating, greereyecontact, alofi2024pedestrian}. One shared person
embedding that feeds light task heads is the natural design for such
systems, and current unified human-centric models do exactly
this~\cite{ci2023unihcp,tang2023humanbench,wang2025hulk}.

The GDPR classifies personal data as biometric when they result from technical processing of a person's physical, physiological or behavioral characteristics and ``allow or confirm the unique identification'' of that person. A face or body embedding is produced by such processing, so if identity can be recovered from it, the embedding may itself constitute biometric data. Biometric data used for identification and any data revealing racial or ethnic origin belong to special categories whose processing is prohibited unless an exception applies~\cite{gdpr2016}.
The EU AI Act prohibits biometric categorization that infers race and treats
emotion recognition as high-risk and restricts it in workplaces and schools~\cite{aiact2024}. For driver monitoring
specifically, EU type-approval law requires drowsiness and distraction
warnings to work without identifying the occupant and without retaining
data beyond what the function needs~\cite{gsr2019,ddaw2021,addw2023}. Face
analysis systems are also known to show demographic
differentials~\cite{grother2019frvt,buolamwini2018gender}, which matters in
uses such as security screening. These constraints call for a shared representation that supports the target tasks while encoding as little identity and demographic information as possible, and for a reliable way to measure how much it still contains.

We provide such a measurement for a multitask face-and-body embedding
trained on top of frozen CLIP~\cite{radford2021learning} and
DINOv2~\cite{oquab2024dinov2} ViT-B backbones. Our protocol uses a learned
attacker trained and evaluated on disjoint identities, a fixed utility
tolerance on nine tasks, and reference matchers to calibrate the scale. The central result is that \emph{identity remains recoverable from the task outputs alone}. An attacker given only the 154 task-head outputs verifies identity nearly as well as one given the full embedding, and even hard decisions (class labels and coarse keypoint and gaze bins) remain well above chance. We refer to this as the \emph{output-only floor}: the identity information recoverable when a system releases nothing but its task outputs, which is the least it can release while still serving its tasks.
Quantizing the outputs into hard decisions reduces this leakage only modestly while degrading utility sharply. This has implications for how erasure results should be interpreted: if any small readout of the shared embedding carries identity, removing identity from the embedding is likely to remove information the tasks rely on. Our erasure experiments are consistent with this view. Every method we tested either leaves identity recoverable by a learned attacker or degrades at least one task beyond tolerance. Output-only leakage is not specific to our models: the released checkpoints of two public
multitask models, FaceXFormer~\cite{narayan2025facexformer} for faces and
Hulk~\cite{wang2025hulk} for bodies, produce outputs that identify people
outside their training data at least as well as ours.

Recent work measures identity in frozen foundation-model embeddings and finds that a class-mean projection largely suppresses it to a learned verifier~\cite{george2026measurement}. We instead ask how much identity survives in what a \emph{trained multitask system} releases, with utility evaluated separately for each task. Our utility tolerance (2 percentage points for accuracy and F1, 5\% relative for error metrics) is a design choice. The AUC values do not depend on it, and every operating point is reported with its utility cost so that other thresholds can be applied (Fig.~\ref{fig:frontier}). Additionally, we also evaluate leakage with a learned attacker rather than a fixed similarity measure (Sec.~\ref{sec:cosine}).

\textbf{Contributions.}
\begin{itemize}
\item An \emph{output-only floor} for identity leakage: CelebA
verification AUC from the head outputs alone (0.85--0.91 over two backbones
and three seeds), from hard decisions (0.67--0.84), and from every
individual head with at least eight outputs; random projections of the
embedding to the same width leak at least as much (Sec.~\ref{sec:floor}).
The same leakage appears in two public multitask models, at 0.92 on
uncontaminated face and body identities (Sec.~\ref{sec:public}).
\item A single-protocol audit of three erasure families on the same
models: linear subspace removal (ISP, iterative INLP and LEACE), training-time
gradient reversal, and two nonlinear erasers (MANCE++ and Obliviator). None
reaches low leakage while keeping all nine tasks within tolerance
(Sec.~\ref{sec:erasure}).
\item Evidence that the attacker decides the conclusion: after linear
identity removal, cosine verification looks erased while a learned
attacker still verifies identity, and cosine rank-1 can even rise
(Sec.~\ref{sec:cosine}).
\end{itemize}

\section{RELATED WORK}
\label{sec:related}

\textbf{Unified human representations.} Human-centric models now share one
backbone or representation across pose, parsing, attribute, pedestrian and
face tasks: UniHCP~\cite{ci2023unihcp}, HumanBench~\cite{tang2023humanbench},
Hulk~\cite{wang2025hulk}, SOLIDER~\cite{chen2023beyond}, and single-stage
multi-person models~\cite{jin2024you}; FaceXFormer~\cite{narayan2025facexformer}
does the same for facial analysis, and a recent survey reviews this
direction~\cite{tang2025humancentric}. Vision--language features are also
used directly for driver-activity and distraction
recognition~\cite{greer2024driveractivity,hasan2024vision}, gesture understanding \cite{bossen2025can}, and facial
expression recognition~\cite{foteinopoulou2024emoclip}. These works
optimize and report task accuracy; to our knowledge, none measures how much
identity or demographic information the shared representation, or its task
outputs, expose. We measure FaceXFormer and Hulk in
Sec.~\ref{sec:public}.

\textbf{Measuring what representations leak.} It is well established that learned representations encode more information than their task requires.
A gender classifier's
representation identifies FaceScrub  individuals well above chance, and
adversarial censoring barely changes this~\cite{song2020overlearning};
their attacker reads an internal layer of a single-task model and
classifies a closed set of identities, whereas we read only the outputs of
a multitask model and verify identities the attacker never saw.
Conversely, face-recognition templates predict up to 74 of 113 soft-biometric
attributes~\cite{terhorst2020beyond,dantcheva2016soft}, face images can be
reconstructed from templates~\cite{mai2019reconstruction}, and suppressed
attributes can be recovered by stronger
probes~\cite{rot2024privacyprober}; see~\cite{meden2021privacy} for a
survey of face privacy enhancement and its evaluation. A training adversary
at chance does not imply erasure: a freshly trained probe can still recover
the attribute~\cite{elazar2018adversarial}. Multitask models also carry
other privacy risks, such as membership inference~\cite{yan2024mtlleak}.
The closest work to ours is George et al.~\cite{george2026measurement}, who
measure identity in frozen CLIP, DINOv2/v3 and SSCD embeddings with ridge
and MLP verifiers on identity-disjoint splits at TAR@FAR$=10^{-4}$, compare
with face-recognition models, and remove identity with a class-mean
subspace projection (ISP) after which their MLP verifier's TAR falls close
to zero. We
follow the same identity-disjoint principle but ask a different question:
whether identity survives in what a \emph{trained multitask} system
releases, down to its task outputs and hard decisions, with utility judged
per task against a fixed tolerance, and with cosine and learned attackers
reported side by side. Given these differences in models, metric and ISP implementation (Sec.~\ref{sec:erasure}), our post-removal results complement rather than contradict theirs.

\textbf{Removing sensitive information.} Training-time methods attach an
adversary through gradient reversal~\cite{ganin2015unsupervised,ganin2016domain}
or a similar min--max
objective~\cite{edwards2016censoring,xie2017controllable,roy2019mitigating},
including for faces~\cite{morales2021sensitivenets,dhar2021pass}. Post-hoc
linear methods project out a concept subspace: INLP~\cite{ravfogel2020null},
R-LACE~\cite{ravfogel2022linear}, LEACE, which provably blocks every linear
classifier~\cite{belrose2023leace}, and ISP for
identity~\cite{george2026measurement}. Linear guarantees do not extend to
nonlinear probes~\cite{ravfogel2022kernel,ravfogel2023loglinear}, and perfect
erasure can require destroying information the concept shares with other
variables~\cite{chowdhury2025fundamental}. Nonlinear
erasers target this gap: MANCE~\cite{avitan2026mance},
Obliviator~\cite{akbari2025obliviator}, and density
matching~\cite{saillenfest2025nonlinear}. Obliviator's authors already
report a utility cost for nonlinear guardedness. We test representatives of
all three families on the same models under one protocol.

\section{SETUP}
\label{sec:setup}

\begin{figure*}[t]
\centering

\includegraphics[width=\textwidth]{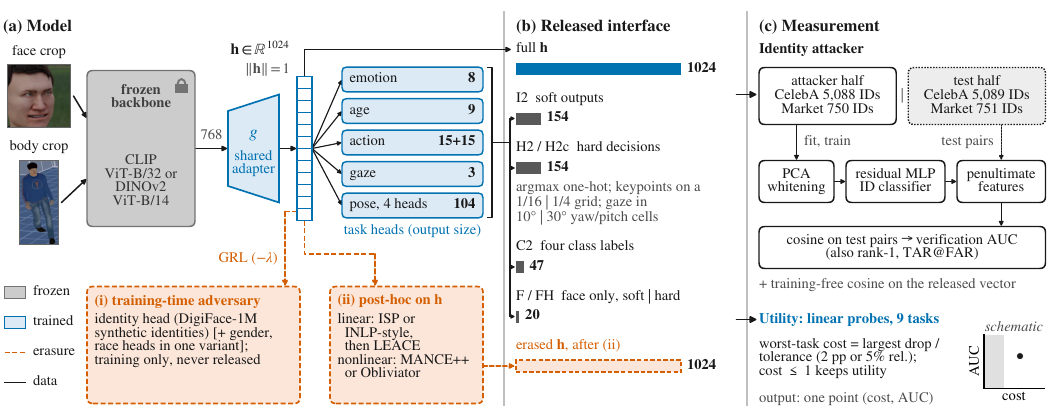}
\caption{Method overview. (a) A face or body crop passes through a frozen
backbone and one shared trainable adapter $g$ to a unit-norm
$\mathbf{h}\in\mathbb{R}^{1024}$ that every task head reads (numbers: output
sizes; landmark, occlusion and parsing heads omitted). Dashed marks the two
erasure points: (i) a training-only adversary that reads $\mathbf{h}$
through gradient reversal and is never released, and (ii) post-hoc erasure
of $\mathbf{h}$ fit without test identities. (b) The released interface is
the attacker's only input; bar length is proportional to dimension. (c) On
identity-disjoint halves, the attacker is whitened and trained on the
attacker half only; test pairs are scored by the cosine of its penultimate
features and by a training-free cosine. Utility is the worst of nine linear
probes on the same released vector, in tolerance units, so each release
yields one (cost, AUC) point (inset: schematic, not data). Thumbnails are
synthetic renders from DigiFace-1M~\cite{bae2023digiface} and
RandPerson~\cite{wang2020randperson}.}
\label{fig:method}
\end{figure*}

\subsection{Models}
Fig.~\ref{fig:method} summarizes the pipeline. A frozen backbone maps a face or body crop to a 768-D feature: the pooled
class token of CLIP ViT-B/32~\cite{radford2021learning} or the mean patch
token of DINOv2 ViT-B/14~\cite{oquab2024dinov2}. A trainable adapter (two
stacked two-layer MLPs, $768\!\to\!1024\!\to\!1024$ and
$1024\!\to\!1024\!\to\!1024$) maps it to a unit-norm shared vector
$\mathbf{h}\in\mathbb{R}^{1024}$, and MLP task heads read $\mathbf{h}$
(the parsing head reads the backbone's patch map instead). In the primary models, face and body crops pass through
the \emph{same} adapter (``one adapter''); a second CLIP variant uses a
separate adapter per crop type (``two adapters''). All models train for
80{,}000 steps with AdamW, with task losses balanced by
GradNorm~\cite{chen2018gradnorm}; the last checkpoint is scored. We train
three seeds per model.

The training tasks are facial expression (8 classes,
FER-2013~\cite{goodfellow2015challenges}), age (9 brackets,
UTKFace~\cite{zhang2017age}), 54 facial landmarks
(SF-TL54~\cite{kuzdeuov2022sftl54}), face occlusion
(FaceOcc~\cite{yin2022faceocc}), action (15 classes;
HAR~\cite{kaggle_har} and Penn Action~\cite{zhang2013actemes}), 3D gaze
(MPIIGaze~\cite{zhang2019mpiigaze}), 2D body pose
(MPII~\cite{andriluka2014human}, Penn Action, and COCO-WholeBody body and
feet~\cite{jin2020whole}) and human parsing (CIHP~\cite{gong2018instance}).%
\footnote{The model is also trained on a video-based intoxication task. We exclude it from the utility evaluation because its sober class is drawn from only two videos, too few for a reliable estimate.}

\subsection{Identity attacker}
We split each identity dataset into two identity-disjoint halves. CelebA
face crops~\cite{liu2015deep} give 5{,}088 attacker identities and 5{,}089
test identities (100{,}300 test images); Market-1501 person
crops~\cite{zheng2015scalable} give 750 and 751, with same-camera pairs
excluded. The learned attacker is a residual MLP (three blocks, width 1024)
trained as an identity classifier on the attacker half; test pairs are
scored by the cosine of its penultimate features. Its input is
PCA-whitened on its own training split, which makes it invariant to
rotations of the representation; without whitening it under-reads
low-rank embeddings. We also report the raw cosine attacker, which needs no
training. The headline metric is verification AUC (chance 0.5); we also
compute TAR at fixed FAR and rank-1. Each cell has a 95\% confidence
interval from 500 bootstrap resamples of test identities; seed variation is
reported separately as the min--max range over three seeds. Unless stated
otherwise, all numbers are learned-attacker AUC on CelebA.

Sensitive attributes are measured on FairFace~\cite{karkkainen2021fairface}
gender and race with a fresh whitened MLP, as balanced accuracy (chance 0.50
and 0.14).

\subsection{Utility and tolerance}
Utility is measured by linear probes on the frozen representation for nine
tasks: FER-2013 emotion, AffectNet
emotion and age~\cite{mollahosseini2019affectnet,fard2026affectnetplus}
(held out), HAR action, MPIIGaze, MPII pose, and held-out pose on
LSP~\cite{johnson2010clustered}, OCHuman~\cite{zhang2019pose2seg} and
CrowdPose~\cite{li2019crowdpose}. A representation \emph{keeps utility} when every task stays
within 2 percentage points (accuracy, F1) or 5\% relative (errors) of the
unmodified model. We report the \emph{worst-task cost} in tolerance units:
the largest degradation divided by its tolerance, so values above 1 break
utility.

\subsection{Reference matchers}
To calibrate what an AUC means on these splits, we score dedicated matchers
with the same attacker code and rows: ArcFace~\cite{deng2019arcface}
(InsightFace \texttt{buffalo\_l}) on CelebA reaches AUC 0.981 (cosine) and
0.982 (learned), and OSNet-AIN~\cite{zhou2022learning} trained only on
MSMT17 reaches 0.968 and 0.974 on Market-1501 (supplementary
Table~S2).

\section{IDENTITY LIVES IN THE OUTPUTS}
\label{sec:floor}

\begin{table}[t]
\caption{Output-only floor. CelebA and Market-1501 learned-attacker
verification AUC (chance 0.5) when the attacker sees only what an
interface releases, and the worst-task utility cost of that interface
(tolerance units; $>1$ breaks utility). Ranges over three seeds.
I2: soft outputs of the headline heads; H2/H2c: fine/coarse hard decisions;
C2: four class labels; F/FH: face heads only, soft/hard; R/P: random/PCA
projections of $\mathbf{h}$ to the width of I2 and F (utility not
measured; width 47 in supplementary Table~S4).}
\label{tab:floor}
\centering
\footnotesize
\setlength{\tabcolsep}{2.6pt}
\begin{tabular}{@{}llccc@{}}
\toprule
Interface (dim) & & CelebA & Market & Cost \\
\midrule
\multirow{2}{*}{Full $\mathbf{h}$ (1024)}
  & CLIP   & 0.940--0.941 & 0.696--0.715 & ref. \\
  & DINOv2 & 0.888--0.891 & 0.766--0.776 & ref. \\
\midrule
\multirow{2}{*}{I2 soft (154)}
  & CLIP   & 0.893--0.907 & 0.651--0.684 & 0.89--1.87 \\
  & DINOv2 & 0.849--0.855 & 0.706--0.722 & 0.92--1.00 \\
\multirow{2}{*}{H2 hard (154)}
  & CLIP   & 0.832--0.841 & 0.566--0.572 & 2.9--4.1 \\
  & DINOv2 & 0.786--0.795 & 0.582--0.596 & 3.5--3.9 \\
\multirow{2}{*}{H2c coarse (154)}
  & CLIP   & 0.802--0.807 & 0.548--0.557 & 5.0--6.3 \\
  & DINOv2 & 0.755--0.766 & 0.571--0.572 & 4.4--4.8 \\
\multirow{2}{*}{C2 labels (47)}
  & CLIP   & 0.760--0.764 & 0.542--0.551 & 13--19 \\
  & DINOv2 & 0.687--0.710 & 0.550--0.563 & 14--15 \\
\midrule
\multirow{2}{*}{F face (20)}
  & CLIP   & 0.859--0.873 & 0.614--0.632 & --- \\
  & DINOv2 & 0.814--0.824 & 0.637--0.668 & --- \\
\multirow{2}{*}{FH face hard (20)}
  & CLIP   & 0.749--0.752 & 0.541--0.547 & --- \\
  & DINOv2 & 0.673--0.685 & 0.551--0.555 & --- \\
\midrule
\multirow{2}{*}{R154 random}
  & CLIP   & 0.923--0.924 & 0.685--0.710 & --- \\
  & DINOv2 & 0.876--0.877 & 0.746--0.753 & --- \\
\multirow{2}{*}{P154 PCA}
  & CLIP   & 0.923--0.926 & 0.691--0.707 & --- \\
  & DINOv2 & 0.875--0.880 & 0.754--0.762 & --- \\
\multirow{2}{*}{R20 random}
  & CLIP   & 0.873--0.882 & 0.620--0.641 & --- \\
  & DINOv2 & 0.824--0.832 & 0.656--0.679 & --- \\
\multirow{2}{*}{P20 PCA}
  & CLIP   & 0.885--0.891 & 0.634--0.652 & --- \\
  & DINOv2 & 0.833--0.838 & 0.674--0.686 & --- \\
\bottomrule
\end{tabular}
\end{table}

\begin{figure}[t]
\centering
\includegraphics[width=\columnwidth]{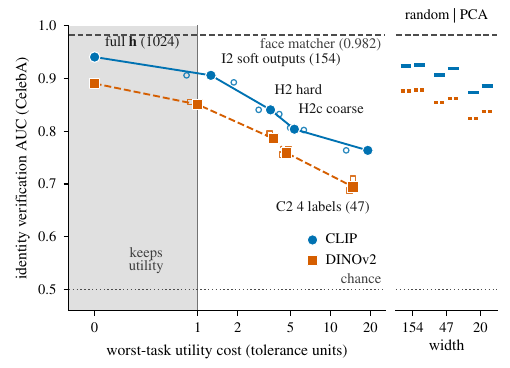}
\caption{Output-only floor. Each point is one release interface: the full
embedding $\mathbf{h}$, the soft head outputs (I2), fine and coarse hard
decisions (H2, H2c) and four class labels (C2). $x$: worst-task utility
cost over nine tasks in tolerance units (shaded: within tolerance;
symmetric-log axis). $y$: learned-attacker CelebA verification AUC (small
marks: three seeds; large marks: medians). Releasing less lowers AUC by at
most 0.18--0.20 at a cost of up to 13--19 tolerance units; no interface
nears chance. Dashed: a dedicated face matcher (0.982).}
\label{fig:floor}
\end{figure}

\textbf{Output interfaces.} A deployed system need not release
$\mathbf{h}$; it can instead release only the task predictions. We therefore give
the attacker exactly what an interface would release
(Table~\ref{tab:floor}). \emph{I2} concatenates the soft outputs of the
heads behind the headline tasks: emotion (8 logits), age (9), the two
action heads (15 each), gaze (3) and four body-pose heads (104 keypoint
coordinates), 154 numbers in all. \emph{H2} replaces these with hard
decisions: one-hot argmax labels, keypoints snapped to a $1/16$ image grid,
and gaze in $10^\circ$ yaw/pitch cells; \emph{H2c} uses a $1/4$ grid and
$30^\circ$ cells. \emph{C2} releases only the four class labels (47 one-hot
dimensions). For a face-only deployment, \emph{F} releases the emotion, age
and gaze outputs (20 numbers) and \emph{FH} their hard versions. The
identity heads, gender and race are never part of any interface. The
attacker, splits and seeds are those of Sec.~\ref{sec:setup}; the only
change is its input.\footnote{The gaze head can use the true head pose
where a dataset provides it; all utility numbers here give it zero head
pose, which removes that advantage. This changes no tolerated/broken
verdict.}

\textbf{The output-only floor is high.} From the 154 soft outputs, the attacker
verifies CelebA identities with AUC 0.893--0.907 (CLIP) and 0.849--0.855
(DINOv2), against 0.940--0.941 and 0.888--0.891 from the full embedding.
Releasing the outputs instead of $\mathbf{h}$ removes only 0.03--0.05 AUC.
For scale, a dedicated face matcher reaches 0.98 on the same split
(Sec.~\ref{sec:setup}), so the outputs are far from a face recognizer but
far above chance. On Market-1501 the output-only leakage is lower (0.65--0.72), in line
with the much weaker body identity in $\mathbf{h}$ itself (0.70--0.78).
This reflects our model rather than body outputs in general: a public body
model's outputs reach 0.92 (Sec.~\ref{sec:public}).

\textbf{Not a few leaky heads.} Scored one head at a time (seed 42,
supplementary Table~S1), every head with at least eight outputs verifies
CelebA identity at 0.82--0.89 (CLIP) and 0.75--0.84 (DINOv2); the eight
emotion logits alone give 0.824 and 0.752. This includes the body-pose and
action heads applied to face crops, whose outputs have no task meaning
The leakage is therefore better explained by the fact that any small readout of $\mathbf{h}$ carries identity than by the task semantics encoding identity.
Matched-width controls confirm
this. Random and PCA projections of $\mathbf{h}$ to 154 dimensions give
0.923--0.926 (CLIP) and 0.875--0.880 (DINOv2), 0.02--0.03 \emph{above}
I2 with non-overlapping seed ranges, and at 20 dimensions they match or
exceed the face heads F (Table~\ref{tab:floor}). The task outputs are
thus about as identifying as any comparable readout of $\mathbf{h}$, and
slightly less than a random one: task training does not route identity
away from what the system releases.

\textbf{Hard decisions still leak.} Quantizing the outputs lowers leakage
but never brings it near chance. Fine hard decisions (H2) give
0.83--0.84 / 0.79--0.80 (CLIP / DINOv2) and coarse ones (H2c) 0.80--0.81 /
0.76--0.77. Four class labels (C2) still give 0.76 / 0.69--0.71, and the
face-only deployment that releases an emotion label, an age bracket and a
$10^\circ$ gaze cell (FH) gives 0.75 / 0.67--0.69. Seeds agree within about
0.02 throughout.

\textbf{Releasing decisions is not a fix.} Every hard interface is far
outside utility tolerance: worst-task cost 2.9--4.1 for H2, 4.4--6.3 for
H2c and 13--19 for C2, almost always on held-out AffectNet emotion. The soft
outputs I2 sit at the edge: within tolerance on one of three CLIP seeds and
on all three DINOv2 seeds, two of them exactly at the boundary. The face
interfaces cannot serve the body tasks, so we report no nine-task cost for
them; on the face tasks alone they are out of tolerance.%
\footnote{For FH, the standard probe cannot be run: many images share
identical hard outputs, and the probe's de-duplication then removes whole
classes.} An interface that releases less therefore buys a modest drop in
identity at a large cost in utility (Fig.~\ref{fig:floor}).

\section{THE SAME LEAKAGE IN PUBLIC MULTITASK MODELS}
\label{sec:public}

\begin{table}[t]
\caption{Output-only leakage of two public multitask models: learned-attacker
verification AUC (one released checkpoint each, attacker seed 42; 95\% CI
half-widths $\le$0.008). O: non-demographic task outputs; OD: O plus the
gender (and race) outputs; H: pooled internal representation.
$^\dagger$Images seen in the model's training.}
\label{tab:public}
\centering
\footnotesize
\setlength{\tabcolsep}{3pt}
\begin{tabular}{@{}llcccc@{}}
\toprule
Model & Evaluation set & IDs & O & OD & H \\
\midrule
\multirow{2}{*}{FaceXFormer}
  & CelebA$^\dagger$       & 5{,}089 & 0.927 & 0.935 & 0.923 \\
  & DigiFace-1M            & 2{,}707 & 0.918 & 0.925 & 0.942 \\
\midrule
\multirow{3}{*}{Hulk}
  & Market-1501$^\dagger$  & 751     & 0.928 & 0.935 & 0.969 \\
  & Market-1501 test IDs   & 375     & 0.922 & 0.925 & 0.956 \\
  & RandPerson             & 1{,}000 & 0.918 & 0.920 & 0.984 \\
\bottomrule
\end{tabular}
\end{table}

The leakage could be a property of our adapter and training recipe. We
therefore apply the same attacker and identity splits to two public
multitask models, each with the authors' released checkpoint and
preprocessing. FaceXFormer~\cite{narayan2025facexformer} (Swin-B) predicts
face parsing, landmarks, head pose, landmark visibility, attributes, age,
gender and race in one forward pass. Its \emph{O} interface concatenates
68 landmarks, head pose, 29 visibility logits, 39 CelebA attribute logits
(all but \texttt{Male}), 8 age logits and the area fractions of 11 parsing
classes: 226 numbers. Hulk~\cite{wang2025hulk} (ViT-B) is a human-centric
generalist; its \emph{O} interface concatenates 25 pedestrian attributes
(all PA-100k attributes but \texttt{Female}), 17 COCO keypoints with
scores, and the area fractions of 20 parsing classes: 96 numbers.
\emph{OD} adds the demographic outputs back, and \emph{H} is a pooled
internal representation (FaceXFormer's fused map before its task decoder;
Hulk's backbone tokens). Both models saw some of our evaluation images in
training: FaceXFormer trains on CelebA, and Hulk's attribute task trains
on Market-1501 training images. We therefore add uncontaminated sets:
synthetic DigiFace-1M faces~\cite{bae2023digiface}, the Market-1501 test
identities, and synthetic RandPerson bodies~\cite{wang2020randperson}.

Both models leak heavily from their outputs (Table~\ref{tab:public}). We
quote the sets each model did not see in training: FaceXFormer's outputs give 0.918 on DigiFace-1M, and Hulk's give 0.922 on the Market-1501 test identities and 0.918 on RandPerson. Training exposure changes little, since the contaminated sets are within 0.01 of these. Demographic outputs add at most 0.008. Our models never trained on CelebA or Market-1501, so we compare them against these unseen sets. FaceXFormer's outputs on unseen
synthetic identities leak at least as much as ours do on CelebA (0.918 vs.\ 0.849--0.907; different evaluation sets, so this comparison is indicative), and releasing them instead of its internal representation lowers AUC by only 0.024 (0.918 vs.\ 0.942). Hulk's outputs on the unseen Market-1501 test identities leak far more than ours do on Market-1501 (0.922 vs.\ 0.65--0.72), so the weak body leakage of Sec.~\ref{sec:floor} comes from our model's weak body identity, not from body-task outputs as such. These are single-checkpoint, single-attacker-seed
measurements, and we did not measure either model's utility.

\section{ERASURE STOPS SHORT}
\label{sec:erasure}

\begin{figure*}[t]
\centering
\includegraphics[width=\textwidth]{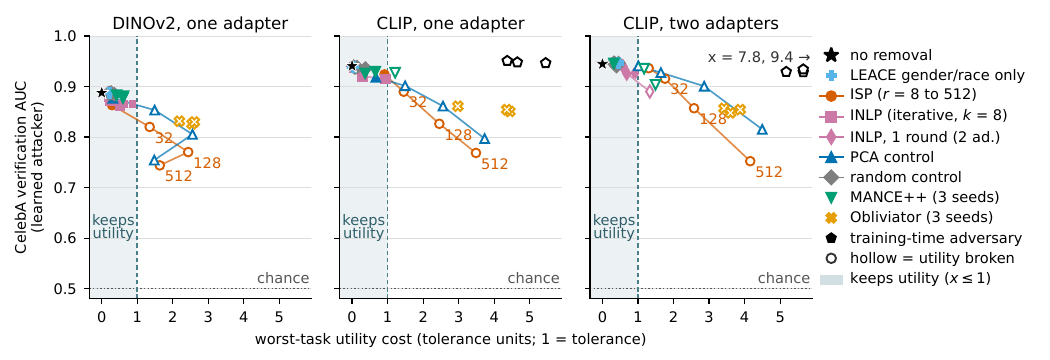}
\caption{Identity--utility frontier. $x$: utility cost of the worst of nine
linear-probe tasks in tolerance units (1 = a task lost 2 points or 5\%
relative; shaded: every task within tolerance). $y$: learned-attacker CelebA
verification AUC (95\% CIs are smaller than the marks). Linear erasers and
controls are shown at $r=8,32,128,512$ (seed 42; small marks: the same INLP rank on seeds 43 and 44, hollow
where utility breaks). INLP is iterative on the
one-adapter models and single-round on the two-adapter model. MANCE++ and Obliviator
(three seeds) erase gender and race, not identity; the training-time adversary is shown for three seeds on both CLIP models (two two-adapter marks lie beyond the axis, at the costs printed). Hollow marks break utility.}
\label{fig:frontier}
\end{figure*}

If identity is carried by every small readout of $\mathbf{h}$, removing it
from $\mathbf{h}$ should also remove what the tasks read. We test this with
three families of erasure, each scored by the same attacker and utility
probes (Fig.~\ref{fig:frontier}).

\subsection{Post-hoc linear removal}
\textbf{Methods.} Each method fits a projection on the attacker-half CelebA
identities (never on test identities) and is applied to $\mathbf{h}$; the
attacker and the utility probes are then retrained on the projected
features. \emph{ISP}~\cite{george2026measurement} stacks the centered
identity class means of the 5{,}066 attacker identities with at least two
images ($\approx$102k images), takes the top-$r$ left singular vectors
$U_r$ and applies $P=I-U_rU_r^\top$.
\emph{INLP}~\cite{ravfogel2020null} fits a 5{,}066-way ridge classifier
on the same rows, removes the top $k{=}8$ singular directions of its weight
matrix, refits on the projected features, and repeats until $r$ directions
are removed. On the two-adapter model we ran only a single round (top-$r$
directions of one fit). After either, \emph{LEACE}~\cite{belrose2023leace} removes
gender (1 direction) and race (6 directions), fit on 52{,}046 FairFace
rows. We sweep $r\in\{8,32,128,512\}$ of 1024 and compare with two
controls that remove the top-$r$ PCA directions or $r$ random directions
before the same LEACE step. Our ISP follows the estimator of George et
al.\ but differs in four ways: it is fit in-domain on about 5k identities
(theirs: 320 identities, also across datasets), it sweeps a fixed rank
instead of choosing one per encoder, it does not re-normalize after
projection, and it is followed by LEACE. Linear removal is run on seed 42
of each model, and the best tolerated setting is repeated on the other two
seeds.

\textbf{Results.} The lowest CelebA AUC that keeps utility is
0.862--0.866 on DINOv2 (INLP $r{=}512$, three seeds, from 0.888--0.891;
ISP $r{=}8$ gives 0.863 on seed 42), 0.915--0.921 on one-adapter CLIP
(INLP $r{=}512$ on two seeds; on the third, $r{=}512$ misses tolerance by
0.002 and $r{=}128$ gives 0.921) and 0.925--0.926 on two-adapter CLIP
(single-round INLP $r{=}128$). Iterating INLP helps, but little: against a
single round fit on the same rows, its best tolerated AUC
is 0.011--0.015 lower on DINOv2 and 0.000--0.009 lower on CLIP. Settings that push
lower break utility: DINOv2 ISP $r{=}512$ reaches 0.744 at a worst-task cost
of 1.6, and ISP at $r\ge32$ is out of tolerance in every model. The targeted
projections do little better than removing the same number of top PCA
directions: at each rank, PCA lands close to ISP on both axes, while random
directions leave AUC unchanged. Linear removal therefore trades identity
against utility along roughly the same curve as removing generic
high-variance directions of $\mathbf{h}$.

\subsection{Training-time adversaries}
We train two CLIP models with gradient reversal ($\lambda=1$) and three
seeds each, and report them side by side because they target different attributes. A two-adapter model with an identity adversary (trained on synthetic DigiFace-1M identities~\cite{bae2023digiface}) reaches CelebA AUC 0.928--0.934, against 0.944--0.949 for its control, and breaks utility on all three seeds: 3D gaze error rises from 6.0--6.1$^\circ$ to 7.7--8.8$^\circ$ (worst-task cost 5.2--9.4), and emotion drops by 4--7 points on FER-2013 and 3--5 macro-F1 points on AffectNet, while action and body pose stay within tolerance. A one-adapter model with identity, gender and race adversaries reaches 0.947--0.951, against 0.940--0.941: leakage rises, FairFace gender becomes easier to read (0.94 vs.\ 0.91), and utility breaks on all three seeds: gaze is again the worst task (6.2--6.3$^\circ$ to 7.6--7.9$^\circ$, cost 4.4--5.4), and FER-2013 emotion drops by 5--6 points. Both adversaries leave identity readily recoverable and break utility.

\subsection{Nonlinear erasure of gender and race}
Linear erasure of gender and race is exact for linear probes (LEACE leaves a
linear probe at chance) but a fresh MLP still reads gender at 0.88--0.92
balanced accuracy. We therefore test two nonlinear erasers with reported
evidence against MLP probes: MANCE++~\cite{avitan2026mance} and
Obliviator~\cite{akbari2025obliviator}, using the authors' code and
default settings. Each is fit on FairFace attacker rows, and its stopping
point is chosen on a held-out FairFace split under a 2-point age budget. We
set a lenient bar, gender $\le0.60$ and race $\le0.25$ balanced accuracy for
a fresh whitened MLP, with all nine tasks within tolerance, and run three
models (CLIP one and two adapters, DINOv2) $\times$ three seeds.

No run meets the bar (0 of 18). On the two one-adapter models, MANCE++
keeps utility in five of six runs but leaves gender at 0.76--0.86 and race
at 0.48--0.58; on the two-adapter model it is out of tolerance on two of
three seeds.\footnote{On one two-adapter seed every MANCE++ step exceeded
the age budget, so selection kept the unerased representation
(supplementary Sec.~S3).} Obliviator
erases more, gender 0.74--0.83 and race 0.37--0.42, and lowers CelebA
identity AUC to 0.83--0.86 as a side effect, but it costs held-out AffectNet
emotion 2.2--4.4 times the tolerance on every model and seed.

\subsection{Reading the three results together}
The pattern across families is the same: what lowers identity or
demographic leakage also lowers the tasks, and what keeps the tasks keeps
CelebA AUC at 0.86 or above. This is consistent with the output-only leakage of
Sec.~\ref{sec:floor}: if the task readouts themselves carry identity,
removing identity removes what the tasks use. It is also consistent with
two descriptive observations we make on the same models: the identity and
demographic subspaces overlap with the task-relevant subspace about as much
as a PCA baseline predicts, and the untreated embedding is already
low-rank (participation ratio about 7--9 of 1024 for the one-adapter
models and about 4 for the two-adapter model). We do not claim either
as a cause.

\section{COSINE EVALUATION OVERSTATES PRIVACY}
\label{sec:cosine}

\begin{table}[t]
\caption{Cosine vs.\ learned attacker after linear identity removal
(CelebA, seed 42). ``None'' applies LEACE for gender and race only.
Rank-1 chance is 0.02\%.}
\label{tab:cosine}
\centering
\footnotesize
\setlength{\tabcolsep}{3pt}
\begin{tabular}{@{}llcccc@{}}
\toprule
 & & \multicolumn{2}{c}{AUC} & \multicolumn{2}{c}{Rank-1 (\%)} \\
\cmidrule(lr){3-4}\cmidrule(l){5-6}
Model & Removal & cosine & learned & cosine & learned \\
\midrule
\multirow{4}{*}{DINOv2}
 & none        & 0.691 & 0.888 & 4.3 & 9.9 \\
 & ISP $r$=8   & 0.582 & 0.863 & 4.8 & 9.9 \\
 & ISP $r$=128 & 0.535 & 0.770 & 8.1 & 8.4 \\
 & ISP $r$=512 & 0.526 & 0.744 & 7.0 & 6.2 \\
\midrule
\multirow{4}{*}{CLIP (1 ad.)}
 & none        & 0.798 & 0.939 & 10.7 & 33.0 \\
 & ISP $r$=8   & 0.662 & 0.924 & 12.6 & 31.9 \\
 & ISP $r$=128 & 0.586 & 0.826 & 23.6 & 25.7 \\
 & ISP $r$=512 & 0.570 & 0.769 & 19.4 & 18.3 \\
\bottomrule
\end{tabular}
\end{table}

Table~\ref{tab:cosine} scores the same projected features with both
attackers. Under ISP, cosine AUC on DINOv2 falls to 0.53--0.58, which a
cosine-only evaluation would report as near-complete erasure; the learned
attacker on the same features still reaches 0.74--0.86. On CLIP the gap is
similar (cosine 0.57--0.66, learned 0.77--0.92). Cosine rank-1 can even
\emph{rise} after removal (CLIP: 10.7\% to 23.6\% at $r{=}128$), so the
two cosine metrics disagree about whether removal helped. A single summary
number from a fixed similarity function can thus point the wrong way.
Throughout our experiments the learned attacker was the stronger of the two
in every headline cell, and we recommend that privacy claims for shared
representations report a learned attacker on disjoint identities, next to
cosine scores, with the utility cost at the same operating point.

\section{DISCUSSION AND LIMITATIONS}
\label{sec:discussion}

\textbf{What output-only leakage means for design.} For the systems that motivate
this work, the practical question is what can safely leave the device. Our
results say that for these models neither the embedding nor its task
outputs nor coarse task decisions are identity-free, and that each step
toward releasing less information costs utility faster than it removes
identity. Measured privacy for such systems should therefore be reported
at the level of what is actually released, against a learned attacker.

\textbf{Scope.} Our erasure claims cover two ViT-B backbones, one training
recipe with one or two adapters, and identity measured on CelebA faces and
Market-1501 bodies. The public-model results come from one released
checkpoint each and one attacker seed, without a utility measurement. We tested representative erasers, not all of them; we do not claim that erasure is impossible, only that every method we tested in this setting either left identity recoverable or broke a task. On the two-adapter model, INLP was run as a single round. Linear removal was swept on
one seed per model, with the best tolerated setting replicated on two more. The utility tolerance (2 points / 5\%) is a choice; a looser tolerance moves points across the boundary but not the AUC values themselves. Adding task families to training had no measurable effect on leakage in our models, but that test has wide uncertainty, so we draw no conclusion from it. The ArcFace reference is optimistic: its training data may include CelebA identities.

\section{ETHICAL IMPACT STATEMENT}
\label{sec:ethics}

This study uses only public datasets and collects no new data from people.
Its purpose is defensive: to measure re-identification and demographic
leakage so that system designers do not overstate privacy. The attacker we
describe uses standard components and could also be used to re-identify
people from released outputs; we judge that documenting this risk is more
useful than withholding it, and we release no tool that targets real
deployments. We report gender and race only as attributes to be removed,
using FairFace's labels as given; these categories are coarse and do not
describe how people identify. The reference face matcher (InsightFace
\texttt{buffalo\_l}) is licensed for non-commercial research only.
FaceXFormer and Hulk code and weights are MIT-licensed. One
nonlinear eraser's public code has no license, and we used it for
measurement only. All datasets are public and used for non-commercial
research only; none is redistributed. Where a license is stated, it is
CC BY 4.0 (FairFace, SF-TL54), CC BY-NC-SA 4.0 (MPIIGaze) or a
non-commercial research license (CelebA, UTKFace, MPII, DigiFace-1M,
COCO-WholeBody, Market-1501, AffectNet, Columbia Gaze). For FER-2013,
FaceOcc, HAR, CIHP, Penn Action, LSP, OCHuman, CrowdPose, DIF and
RandPerson we found no license text on a primary page; we use them for
research only.

\section{CONCLUSION}
\label{sec:conclusion}

In a multitask face-and-body embedding, identity is carried by the task
outputs themselves: a learned attacker verifies CelebA identities nearly as
well from 154 head outputs as from the full embedding, and well above
chance from class labels alone, and the same holds for two public
multitask models. Consistent with this leakage, every erasure
method we tested either left identity recoverable or broke a task, and
cosine-similarity evaluation would have reported the opposite. Privacy
claims for shared human representations should be made, and tested, at the
level of what the system releases, with learned attackers on disjoint
identities.

{\small
\bibliographystyle{ieee}
\bibliography{refs}
}

\end{document}